\documentclass[10pt,twocolumn,letterpaper]{article}
\usepackage[pagenumbers]{cvpr}
\usepackage{capt-of}
\usepackage{multicol}
\usepackage[T1]{fontenc}
\usepackage{multirow}
\setlist[itemize]{label=$\bullet$}
\definecolor{linkblue}{rgb}{0.21,0.49,0.74}
\usepackage[pagebackref,breaklinks,colorlinks,allcolors=linkblue]{hyperref}

\title{RGBX-SR: RGB-Guided Intrinsic Super-Resolution}
\author{George Z. Wei\textsuperscript{1}\thanks{Work done during an internship at Adobe.}
  \quad Michael Fischer\textsuperscript{2}
  \quad Krishna Kumar Singh\textsuperscript{2}
  \quad Jae Shin Yoon\textsuperscript{2}\\
  \textsuperscript{1}Carnegie Mellon University \quad \textsuperscript{2}Adobe}
\hypersetup{pdftitle={\thetitle},
  pdfauthor={George Z. Wei, Michael Fischer, Krishna Kumar Singh, Jae Shin Yoon}}

\makeatletter
\apptocmd{\@maketitle}{%
    \begin{center}
        \includegraphics[width=\textwidth]{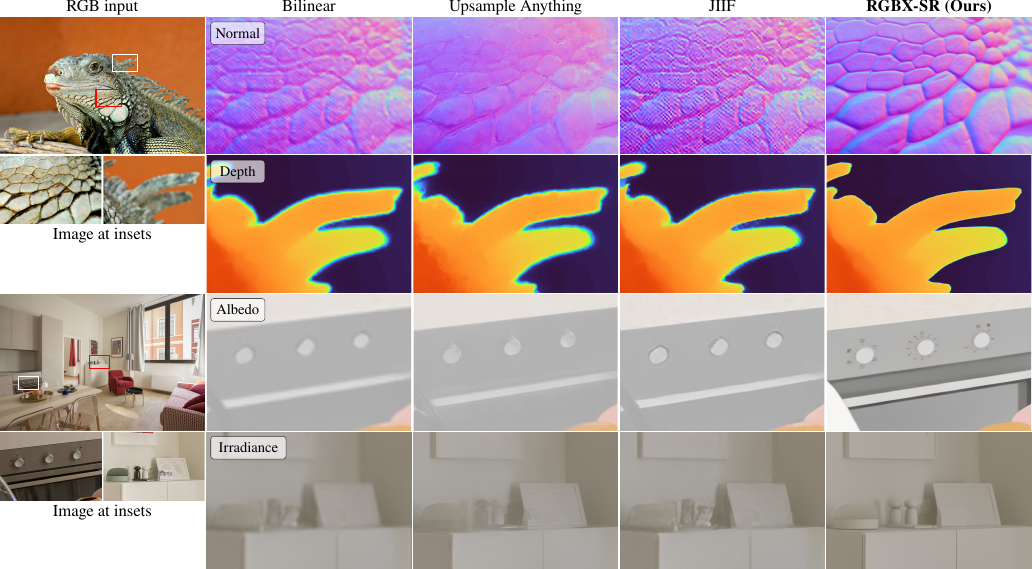}
        \captionof{figure}{\textbf{RGB-guided intrinsic super-resolution.} Our framework uses a high-resolution RGB image to recover fine details and correct inaccurate structures in low-resolution intrinsic predictions. The insets show zoomed-in views for normals, depth, albedo and irradiance.}
        \label{fig:intro}
    \end{center}
}{}{\PackageError{rgbx-sr}{Could not append the teaser to the title}{}}
\makeatother

\begin{document}
\maketitle

\begin{abstract}
Intrinsic properties such as depth, surface normals, albedo, and irradiance support a range of vision and graphics tasks, yet existing prediction models often produce low-resolution outputs. We address the problem of upsampling and restoring low-resolution intrinsic maps using high-resolution RGB images as guidance. A key challenge is that boundaries in RGB images do not necessarily correspond to those in intrinsic maps, as different intrinsic properties exhibit distinct geometric, material, and illumination discontinuities. This makes it difficult to selectively transfer high-frequency details from RGB images. To address this challenge, we propose RGBX-SR, a unified intrinsic super-resolution framework trained across multiple modalities to leverage shared scene information while accounting for their distinct relationships with RGB guidance. We further introduce multi-task boundary supervision to distinguish intrinsic-specific discontinuities and support structural reconstruction. Building on a pretrained flow-based image prior, we adopt two-stage training to first adapt the model to intrinsic reconstruction through conditional flow matching, then specialize it for deterministic, single-step refinement from low-resolution predictions, eliminating iterative sampling at inference. Experiments on high-resolution benchmarks demonstrate the effectiveness of our approach in recovering fine structures and refining intrinsic predictions.
The project page is available at
{\urlstyle{same}\url{https://gzhihongwei.github.io/rgbx-sr/}}.
\end{abstract}

\section{Introduction}
\label{sec:introduction}

An RGB image captures a scene's appearance, while intrinsic properties such as depth, surface normals, albedo, and irradiance describe the geometry, materials, and lighting behind that appearance. While recent generative models have advanced the estimation of these properties from RGB images~\cite{zeng2024rgbx,ke2024marigold,he2025lotus}, many still operate at reduced resolutions, limiting their ability to recover fine details and accurate boundaries from high-resolution (HR) RGB images. Such details are needed for HR applications, including relighting, image editing, and object selection, where errors in intrinsic maps can affect the final results. We therefore address RGB-guided intrinsic super-resolution, using the original HR RGB image to refine low-resolution (LR) intrinsic predictions, as illustrated in \cref{fig:intro}.

\begin{figure}[t]
    \centering
    \includegraphics[width=\linewidth]{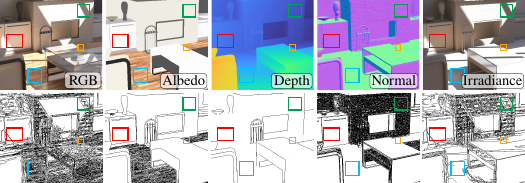}
    \caption{\textbf{One scene, different intrinsic boundaries.} Ground-truth maps (top) and Canny edges (bottom) from one indoor scene. Blue: wood grain appears in RGB/albedo, not depth or normals. Red: a cast shadow changes RGB/irradiance, not albedo or geometry. Green: brickwork adds normal detail without corresponding depth/albedo edges. Orange: a table/floor depth jump occurs despite identical normals. 
    }
    \label{fig:boundary}
\end{figure}

The main challenge is that RGB images and intrinsic maps do not necessarily share the same boundaries. An RGB edge can arise from a depth discontinuity, a change in surface orientation, a material change, or a shadow, but these changes are represented differently across intrinsic modalities. For example, a shadow boundary can appear in RGB and irradiance but not in albedo, while a material boundary can appear in RGB and albedo without a corresponding depth discontinuity, as illustrated in \cref{fig:boundary}. Directly transferring RGB details to intrinsic maps can therefore introduce incorrect structures. Existing RGB-guided upsampling methods~\cite{kopf2007joint,he2010guided,kim2021dkn,tang2021jiif,yoon2024generative} exploit high-resolution image structures, but guidance and target boundaries do not always align. This challenge is further complicated when LR intrinsic predictions already contain missing or misplaced boundaries. 

To address this challenge, we propose RGBX-SR, a unified RGB-guided intrinsic super-resolution framework for depth, surface normals, albedo, and irradiance. We train a single model across all four modalities to leverage shared scene information while accounting for their different structural relationships with RGB guidance. To explicitly supervise these structural differences, the model jointly predicts four boundary types: material, occlusion, shadow, and surface crease. These boundary predictions are supervised using labels derived from ground-truth intrinsic maps, encouraging the shared model to distinguish relevant intrinsic structures from unrelated RGB edges.

We build RGBX-SR on a pretrained flow-based generative model~\cite{flux} to leverage its strong visual representations for understanding scene structures. RGBX-SR is trained in two stages: The first stage uses conditional flow matching~\cite{lipman2023flow,liu2023rectified} with boundary supervision to adapt the generative prior to intrinsic super-resolution and learn boundary-aware representations. The second stage specializes the model for LR-anchored refinement, using the existing prediction as a structural reference to correct inaccurate boundaries and recover fine details with HR RGB guidance in a single deterministic step.

We evaluate RGBX-SR on high-resolution data, including 8K images and LR inputs from existing intrinsic prediction models. Our results demonstrate superior reconstruction quality over previous upsampling methods across depth, surface normals, albedo, and irradiance, while qualitative comparisons on real-world images show sharper boundaries and better preservation of fine structures. These results highlight that our RGB-guided intrinsic super-resolution method can not only increase spatial resolution but also correct structural errors in existing intrinsic predictions.
Our main contributions thus are threefold:
\begin{itemize}[nosep]
    \item \textbf{Unified intrinsic super-resolution.} We introduce a single RGB-guided model for depth, surface normals, albedo, and irradiance, using modality-specific prompts to refine low-resolution intrinsic predictions.

    \item \textbf{Structure-aware learning.} We jointly supervise four types of intrinsic boundaries to help the model distinguish relevant structures from unrelated RGB edges.
    \item \textbf{Two-stage generative adaptation and refinement.} We develop a two-stage training framework combining generative prior adaptation with deterministic LR-anchored refinement to recover fine details and correct structural errors.

\end{itemize}

\section{Related Work}
\label{sec:related}

\noindent\textbf{RGB-to-X Prediction.}
Estimating scene properties from RGB images has progressed from task-specific predictors to multi-modal, generative models for geometry, materials, and illumination. Depth and surface normal estimation have been studied using discriminative models~\cite{candidate_depth_anything_v2,candidate_dsine} and diffusion-based approaches~\cite{ke2024marigold,candidate_geowizard,candidate_stablenormal,he2025lotus}. For intrinsic decomposition, RGB$\leftrightarrow$X~\cite{zeng2024rgbx} estimates material and lighting properties using diffusion models, while related work explores intrinsic decomposition, inverse rendering, and editing and reciprocal image synthesis~\cite{candidate_intrinsic_image_diffusion,candidate_intrinsicanything,candidate_ordinal_shading,gu2026intrinsync,zeng2026rgbxnext,baykal2026resedit}. Intrinsic Images in the Wild~\cite{candidate_intrinsic_images_in_the_wild} introduced relative reflectance annotations, while ReasonX~\cite{dirik2026reasonx} explores MLLM-guided intrinsic decomposition. Marigold V2~\cite{pavlovic2026marigoldv2} further adapts pretrained diffusion transformers for single-step dense prediction across several scene properties. While these methods primarily estimate intrinsic properties from RGB images, our work focuses on super-resolving existing low-resolution predictions using the original high-resolution RGB image.

\noindent\textbf{Image Super-Resolution.}
RGB super-resolution has been studied through learned reconstruction~\cite{candidate_srgan,candidate_swinir}, realistic degradation modeling~\cite{candidate_real_esrgan}, and generative restoration~\cite{candidate_sr3,candidate_diffbir,candidate_seesr}. Recent diffusion-based methods explore efficient sampling, diffusion inversion, and single-step reconstruction~\cite{candidate_resshift,candidate_invsr,candidate_sinsr,candidate_osediff}. CODSR~\cite{chen2026codsr} and FiDeSR~\cite{kim2026fidesr} further address fidelity and detail preservation in one-step super-resolution. Flow matching and rectified flow~\cite{lipman2023flow,liu2023rectified} provide alternative generative formulations, with RFMSR~\cite{candidate_rfmsr} using low-quality-centered transport and two-phase training, and Restora-Flow~\cite{candidate_restora_flow} exploring flow-based restoration guidance. Image-conditional generative adaptation has also been studied through direct fine-tuning~\cite{martingarcia2025e2eft}. Beyond RGB images, depth super-resolution has been addressed through variational regularization~\cite{candidate_atgv_net}, real-world degradation modeling~\cite{candidate_fdsr,wang2025dornet}, and structure-guided reconstruction~\cite{wang2024sgnet}. Unlike methods primarily developed for RGB or depth super-resolution, our approach addresses multiple intrinsic modalities, where reconstruction must account for different geometric, material, and illumination structures.

\noindent\textbf{RGB-Guided Super-Resolution.}
High-resolution RGB images provide spatial guidance for recovering details in lower-resolution estimates. Early approaches used joint bilateral upsampling and guided filtering~\cite{kopf2007joint,he2010guided,he2015fast}, followed by learned and pixel-adaptive filtering ~\cite{wu2018deep,candidate_deep_joint_filtering,candidate_pixel_adaptive_convolution,kim2021dkn}. Guided depth super-resolution has been studied using multi-scale feature fusion~\cite{candidate_msg_net,candidate_ahmf}, implicit interpolation~\cite{tang2021jiif}, and anisotropic diffusion~\cite{metzger2023dada}. More recent approaches account for differences between RGB textures and depth structures through selective feature transfer and structural regularization~\cite{wang2024sgnet,candidate_suft,zhong2026lapnet}. Related depth enhancement methods also use selective RGB guidance~\cite{yan2025signet}. General-purpose guided reconstruction combines low-resolution processing with high-resolution image information~\cite{candidate_bilateral_guided_upsampling,candidate_deep_bilateral_learning,delutio2019pixtransform}, while Generative Portrait Shadow Removal~\cite{yoon2024generative} uses guided upsampling to recover fine details lost during latent diffusion. MatUp~\cite{gauthier2024matup} refines material maps using super-resolved renderings. General-purpose feature upsampling further extends this direction to learned representations~\cite{wimmer2026anyup,seo2026upsample}. However, RGB edges caused by geometry, materials, and illumination do not necessarily correspond to the same boundaries in intrinsic maps. Prior work has addressed edge localization and structure-aware guidance~\cite{xie2015hed,wang2024sgnet,candidate_suft}, while structure-guided restoration has also explored separating unwanted shadow boundaries from image details~\cite{yu2025shadow}. Our framework jointly learns four intrinsic modalities with boundary-type supervision to recover their distinct structures from high-resolution RGB guidance.

\section{Methodology}
\label{sec:method}

\begin{figure*}[t]
    \centering
    \includegraphics[width=\linewidth]{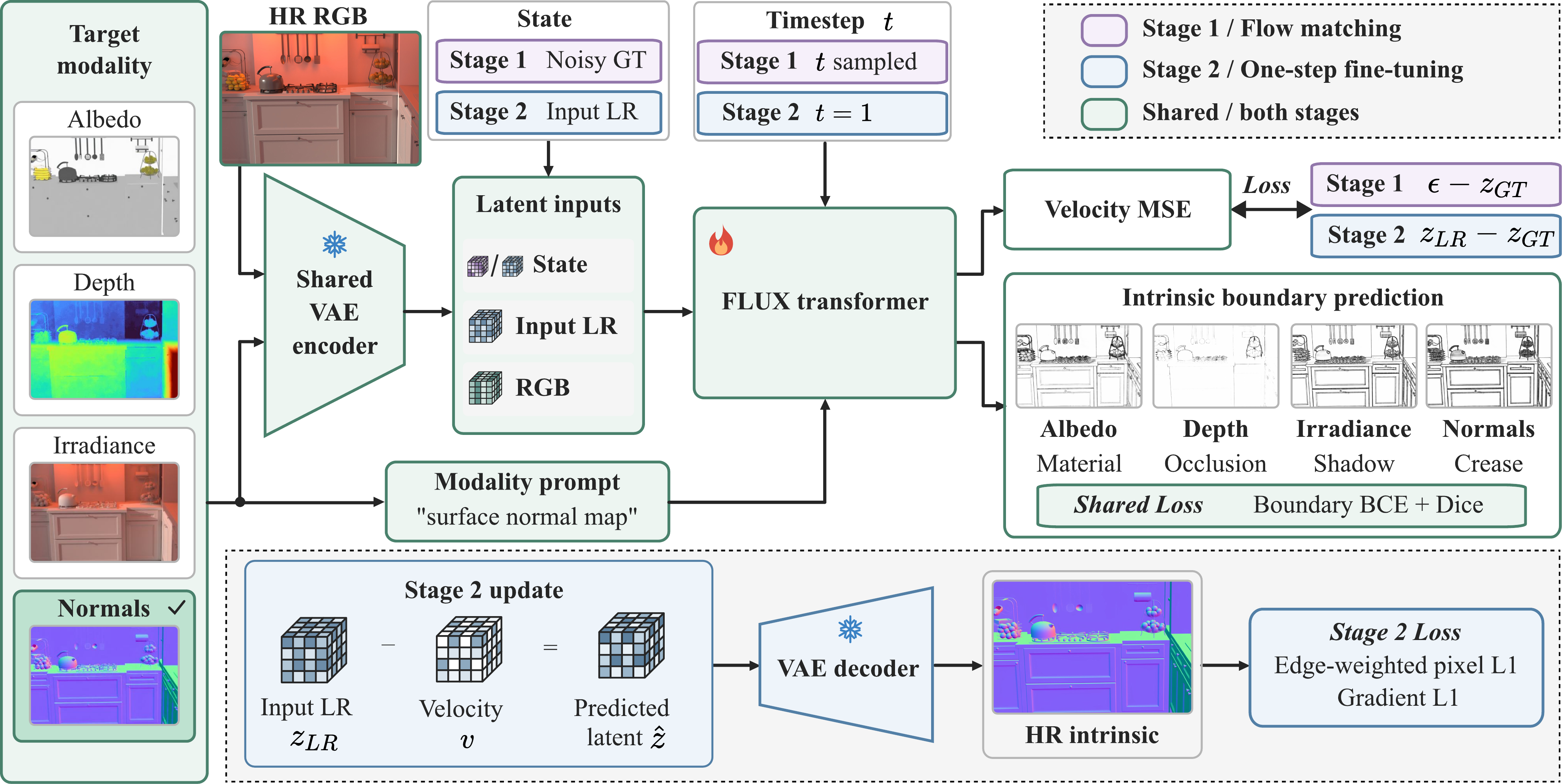}
    \caption{\textbf{RGBX-SR training and inference.} HR RGB and the input LR intrinsic are encoded by a frozen VAE and provided as conditioning inputs to a shared, modality-prompted transformer. Stage 1 (\cref{sec:stage_1}) adapts the pretrained model through conditional flow matching using a noised HR target. Stage 2 (\cref{sec:stage_2}) starts from the LR latent and reconstructs the HR intrinsic in a single refinement step. Four boundary maps are jointly predicted as auxiliary outputs and supervised in both training stages.}
    \label{fig:pipeline}
\end{figure*}

RGBX-SR refines one intrinsic map at a time using an aligned HR RGB guide. The same model is trained across four intrinsic modalities, with the target selected by a text prompt. As illustrated in \cref{fig:pipeline}, training adapts a pretrained image prior through conditional flow matching with boundary supervision (\cref{sec:stage_1}), followed by LR-initialized single-step refinement (\cref{sec:stage_2}).

\subsection{Problem formulation}
\label{sec:formulation}
Let $I\in\mathbb{R}^{H\times W\times3}$ be an HR RGB image and $X_m\in\mathbb{R}^{h\times w\times3}$ an aligned LR estimate of modality $m\in\mathcal{M}=\{\text{albedo, depth, irradiance, normals}\}$. All intrinsic maps are represented as normalized three-channel images. For each training scene, paired HR intrinsic targets $\{Y_j\}_{j\in\mathcal{M}}$ are available, with $Y_j\in\mathbb{R}^{H\times W\times3}$. Given $I$ and $X_m$ as the only image conditions, our goal is to predict the corresponding HR intrinsic $\widehat{Y}_m\in\mathbb{R}^{H\times W\times3}$ on the RGB grid. Since an upstream estimator can introduce missing structures and misplaced boundaries, the task includes correcting the LR estimate, not just interpolating it.

\paragraph{Latent representation and conditioning.}
We bilinearly resize $X_m$ to the RGB grid, obtaining $\widetilde{X}_m$. Depth uses normalized disparity rather than metric distance. Let $E$ and $D$ denote the frozen VAE encoder and decoder. The corresponding latent representations are defined as
\begin{equation}
    z_{\mathrm{GT}}=E(Y_m),\quad z_{\mathrm{LR}}=E(\widetilde{X}_m),\quad z_I=E(I).
\end{equation}
The pretrained FLUX~\cite{flux} transformer $F_\theta$ receives spatially aligned latent tokens of the current state $z$, LR intrinsic $z_{\mathrm{LR}}$, and RGB guide $z_I$, concatenated along the feature dimension of each patch token, a fixed text embedding $e_m$ of the modality prompt and the timestep $t$. Here, $z$ denotes the current latent state, corresponding to the interpolated latent $z_t$ in Stage 1 and the LR latent $z_{\mathrm{LR}}$ in Stage 2:
\begin{equation}
    (\widehat{v},\ell)=F_\theta([z;z_{\mathrm{LR}};z_I],e_m,t).
    \label{eq:conditioned-forward}
\end{equation}
The output projection predicts a latent velocity $\widehat{v}$ for the selected intrinsic modality and four HR boundary logit maps $\ell$, corresponding to material, occlusion, shadow, and surface crease boundaries, in the same forward pass. All transformer weights are fine-tuned while the VAE stays fixed. Joint training uses all four modalities, but each forward pass receives only the LR estimate of the selected modality and the corresponding HR RGB image as image conditions.

\subsection{Stage 1: Conditional Flow Matching}
\label{sec:stage_1}
The first stage adapts the generative prior to intrinsic super-resolution under LR and RGB guidance. We interpolate between the ground-truth latent and Gaussian noise $\epsilon\sim\mathcal{N}(0,\mathbf{I})$, with the corresponding target velocity defined as
\begin{align}
    z_t&=(1-t)\cdot z_{\mathrm{GT}}+t\cdot\epsilon,\\
    v^\star&=\partial_t z_t=\epsilon-z_{\mathrm{GT}}.
\end{align}
Here $t=0$ is clean and $t=1$ is noise. We sample $t\in(0,1)$ from a shifted logit-normal distribution with shift parameter $\alpha=3$. Using $z_t$ as the input state in \cref{eq:conditioned-forward}, we minimize
\begin{equation}
    \mathcal{L}_{\mathrm{flow}}=\mathbb{E}[\|\widehat{v}-(\epsilon-z_{\mathrm{GT}})\|_2^2].
\end{equation}

\paragraph{Joint boundary supervision.}
For each training frame, we extract four soft boundary maps $b_j=\mathcal{B}_j(Y_j)$ from the corresponding HR intrinsic maps using a thin-contour extractor, where $j\in\mathcal{M}$ and $K=|\mathcal{M}|=4$. Boundaries from albedo, depth, irradiance, and surface normals serve as proxies for material, occlusion, shadow, and surface crease boundaries, respectively. These targets are derived from intrinsic maps rather than manually annotated boundary types. Regardless of the selected modality $m$, the model predicts all four boundary maps in each forward pass.

We combine class-balanced binary cross-entropy (BCE) with soft Dice loss~\cite{milletari2016vnet} to account for the small fraction of boundary pixels and encourage boundary overlap. Let $\ell_j$ denote the predicted logits and $\pi_j=\operatorname{sigmoid}(\ell_j)$ the corresponding boundary probabilities. The boundary loss is
\begin{equation}
    \mathcal{L}_{B}=\operatorname{BCE}(\ell,b)+\frac{1}{K}\sum_{j\in\mathcal{M}}\left[1-\operatorname{Dice}(\pi_j,b_j)\right].
\end{equation}
Here, $\operatorname{BCE}$ denotes the normalized, class-balanced BCE computed over all four boundary maps. This auxiliary supervision encourages the shared model to learn modality-specific boundaries rather than copying all RGB edges. The first-stage objective is
\begin{equation}
    \mathcal{L}_1=\mathcal{L}_{\mathrm{flow}}+\lambda_B\mathcal{L}_B.
\end{equation}

\subsection{Stage 2: Single-Step Refinement}
\label{sec:stage_2}
The second stage specializes the Stage-1 model for correcting existing LR intrinsic predictions. Instead of starting from noise, we initialize the latent state from $z_{\mathrm{LR}}$ at $t=1$ and directly predict its correction:
\begin{align}
    (\widehat{v},\ell)&=F_\theta([z_{\mathrm{LR}};z_{\mathrm{LR}};z_I],e_m,1),\\
    \widehat{z}&=z_{\mathrm{LR}}-\widehat{v},\quad \widehat{Y}_m=D(\widehat{z}).
    \label{eq:onestep}
\end{align}
The LR latent serves as both the initial state and a conditioning input, allowing the model to use the existing prediction as a structural reference while refining its boundaries and recovering missing details.

\paragraph{Latent and decoded-image objectives.}
To train the LR-anchored correction, we directly supervise the reconstructed latent against the HR target:
\begin{equation}
    \mathcal{L}_{\mathrm{lat}}=\mathbb{E}[\|\widehat{z}-z_{\mathrm{GT}}\|_2^2].
\end{equation}
We further supervise the decoded image to improve reconstruction accuracy and recover fine structures. Let $A_p\in\{0,1\}$ indicate a band around HR target edges, distinct from the auxiliary boundary maps. We assign higher weights $w_p=1+\lambda_e A_p$ to these regions and minimize
\begin{equation}
    \mathcal{L}_{\mathrm{pix}}=\frac{\sum_p w_p\|\widehat{Y}_p-Y_p\|_1}{3\sum_p w_p}.
\end{equation}
Here, $p$ indexes pixels across the minibatch, and the normalization accounts for the three output channels and the total pixel weights. To further preserve local structure, we match horizontal and vertical image gradients:
\begin{equation}
    \mathcal{L}_{\mathrm{grad}}=\mathbb{E}[{\|\Delta_x\widehat{Y}-\Delta_xY\|_1}+\|\Delta_y\widehat{Y}-\Delta_yY\|_1].
\end{equation}
Here, $\Delta_x$ and $\Delta_y$ denote horizontal and vertical finite differences. Together, these objectives supervise the latent representation, decoded pixel values, and local structural details. The complete second-stage objective is
\begin{equation}
\mathcal{L}_2=\lambda_{\mathrm{lat}}\mathcal{L}_{\mathrm{lat}}+\lambda_{\mathrm{pix}}\mathcal{L}_{\mathrm{pix}}+\lambda_{\mathrm{grad}}\mathcal{L}_{\mathrm{grad}}+\lambda_B\mathcal{L}_B.
\end{equation}
At inference, \cref{eq:onestep} requires a single transformer forward pass and VAE decoding, without random initialization, iterative sampling, or boundary inputs.

Together, the two stages combine boundary-aware generative prior adaptation with LR-anchored reconstruction. This allows RGBX-SR to use the existing intrinsic prediction as a structural reference while correcting inaccurate boundaries and recovering fine details through deterministic, single-step refinement.

\begin{table*}[t!]
\centering
\caption{\textbf{Upsampling across input estimators and modalities.} Rows compare upsamplers; columns identify the estimators used to create the low-resolution intrinsic predictions. We report image-averaged PSNR for depth, albedo, and irradiance, and mean normal angular error in degrees. Bold and underlined values mark the best and second-best methods, respectively.}
\label{tab:upsampling-main}
\vspace{-3mm}
\footnotesize
\setlength{\tabcolsep}{3pt}
\renewcommand{\arraystretch}{1.0}
\begin{tabular*}{\textwidth}{@{\extracolsep{\fill}}lrrrrrrrr@{}}
\toprule
\multirow{2}{*}{\textbf{Upsampler}}
& \multicolumn{3}{c}{\textbf{Depth} PSNR$\uparrow$}
& \multicolumn{3}{c}{\textbf{Normals} Mean$^\circ\downarrow$}
& \multicolumn{1}{c}{\textbf{Albedo} PSNR$\uparrow$}
& \multicolumn{1}{c}{\textbf{Irradiance} PSNR$\uparrow$} \\
\cmidrule(lr){2-4}\cmidrule(lr){5-7}\cmidrule(lr){8-8}\cmidrule(lr){9-9}
& DepthPro & DA3Mono & Marigold V2 & NormalCrafter & Marigold V1.1 & Marigold V2 & Marigold V2 & RGB$\leftrightarrow$X \\
\midrule
Bilinear (LR) & \underline{27.050} & 22.725 & 26.201 & 15.421 & 16.644 & 13.793 & 22.902 & \underline{27.398} \\
Guided Filtering~\cite{he2010guided} & 26.938 & 22.927 & 26.538 & 15.447 & 16.614 & 13.631 & 23.247 & 27.297 \\
JBU~\cite{kopf2007joint} & 26.987 & 22.975 & \underline{26.553} & 15.410 & \underline{16.568} & \underline{13.571} & 23.261 & 27.394 \\
\midrule
AnyUp~\cite{wimmer2026anyup} & 25.929 & 22.988 & 25.529 & 18.720 & 19.421 & 17.575 & \textbf{23.528} & 26.724 \\
DKN~\cite{kim2021dkn} & 26.375 & 22.462 & 25.640 & 15.498 & 16.731 & 14.416 & 22.208 & 26.314 \\
FDKN~\cite{kim2021dkn} & 26.254 & 22.461 & 25.425 & 15.488 & 16.717 & 14.467 & 22.127 & 26.374 \\
Deep Guided Filter~\cite{wu2018dgf} & 26.978 & 22.936 & 26.433 & \underline{15.387} & \underline{16.568} & 13.645 & 23.150 & 27.328 \\
JIIF~\cite{tang2021jiif} & 26.856 & 22.501 & 25.671 & 15.390 & 16.717 & 13.993 & 22.827 & 27.201 \\
PixTransform~\cite{delutio2019pixtransform} & 25.847 & 22.470 & 25.034 & 19.059 & 19.787 & 18.114 & 22.883 & 26.434 \\
Upsample Anything~\cite{seo2026upsample} & 26.960 & \underline{23.046} & 26.506 & 15.562 & 16.675 & 13.709 & 23.338 & 27.339 \\
\midrule
\textbf{RGBX-SR (Ours)} & \textbf{27.425} & \textbf{23.308} & \textbf{26.930} & \textbf{14.833} & \textbf{14.688} & \textbf{13.288} & \underline{23.387} & \textbf{27.818} \\
\bottomrule
\end{tabular*}
\end{table*}

\begin{table*}[t!]
\centering
\caption{\textbf{Ablations.}
Unimodal uses four specialist models versus one multimodal model.
We report results on our test set. 
Dense depth metrics use per-prediction scale/shift alignment; DBE-A is depth-edge accuracy in pixels. %
Bold/underline mark best/second-best, respectively. Notably, our full model scores consistently lowest in Gradient MAE, a metric that corresponds to edge sharpness.
}
\label{tab:ablations}
\vspace{-3mm}
\footnotesize
\setlength{\tabcolsep}{3pt}
\renewcommand{\arraystretch}{1.0}
\begin{tabular*}{\textwidth}{@{\extracolsep{\fill}}lcccccc@{}}
\toprule
\textbf{(a) Geometry} & \multicolumn{3}{c}{\textbf{Depth}}
& \multicolumn{3}{c}{\textbf{Surface normals}} \\
\cmidrule(lr){2-4}\cmidrule(l){5-7}
Variant & SSI-RMSE $\downarrow$ & PSNR $\uparrow$ & DBE-A $\downarrow$
& Mean $^\circ\downarrow$ & SSIM $\uparrow$ & Grad. MAE $\downarrow$ \\
\midrule
Unimodal specialists & 0.05683 & 25.975 & \underline{1.051}
& 12.885 & 0.8095 & \textbf{0.01243} \\
Multimodal, no boundaries & \underline{0.05616} & \textbf{26.104} & 1.075
& \textbf{12.594} & \underline{0.8100} & \underline{0.01249} \\
\textbf{Multimodal + boundaries (Ours)} & \textbf{0.05604} & \underline{26.100} & \textbf{0.952}
& \underline{12.806} & \textbf{0.8111} & \textbf{0.01243} \\
\midrule
\textbf{(b) Appearance} & \multicolumn{3}{c}{\textbf{Albedo}}
& \multicolumn{3}{c}{\textbf{Irradiance}} \\
\cmidrule(lr){2-4}\cmidrule(l){5-7}
 & PSNR $\uparrow$ & SSIM $\uparrow$ & Grad. MAE $\downarrow$
& PSNR $\uparrow$ & SSIM $\uparrow$ & Grad. MAE $\downarrow$ \\
\midrule
Unimodal specialists & \underline{23.454} & \underline{0.8952} & \underline{0.00776}
& 27.051 & 0.9302 & 0.00540 \\
Multimodal, no boundaries & \textbf{23.465} & 0.8923 & 0.00779
& \textbf{27.434} & \textbf{0.9317} & \underline{0.00525} \\
\textbf{Multimodal + boundaries (Ours)} & 23.395 & \textbf{0.8957} & \textbf{0.00743}
& \underline{27.309} & \underline{0.9314} & \textbf{0.00516} \\
\bottomrule
\end{tabular*}
\end{table*}

\begin{table}[t]
\centering
\caption{\textbf{Depth-only comparison.}
PSNR on our test set for depth-only upsamplers. Ours is repeated from
Tab.~\ref{tab:upsampling-main} for comparison.}
\vspace{-3mm}
\label{tab:upsampling-depth}
\footnotesize
\setlength{\tabcolsep}{3pt}
\renewcommand{\arraystretch}{1.0}
\begin{tabular*}{\columnwidth}{@{\extracolsep{\fill}}lrrr@{}}
\toprule
Upsampler
& DepthPro
& DA3Mono
& Marigold V2 \\
\midrule
DADA~\cite{metzger2023dada}                 & \underline{27.012} & \underline{22.578} & \underline{25.960} \\
DORNet~\cite{wang2025dornet}               & 27.011 & 22.529 & 25.862 \\
DuCos~\cite{yan2025ducos}                & 26.974 & 22.462 & 25.794 \\
NAIMA~\cite{nasir2026naima}                & 26.992 & 22.495 & 25.819 \\
Prior Depth Anything~\cite{wang2026PDA} & 23.982 & 21.413 & 23.803 \\
SGNet~\cite{wang2024sgnet}                & 27.011 & 22.462 & 25.833 \\
\midrule
\textbf{RGBX-SR (Ours)}
& \textbf{27.425} & \textbf{23.308} & \textbf{26.930} \\
\bottomrule
\end{tabular*}
\end{table}

\section{Experiments}
\label{sec:experiments}

We evaluate RGBX-SR in terms of reconstruction accuracy, boundary quality, and generalization across intrinsic estimators. We first describe the experimental setup (\cref{sec:setup}) and present quantitative comparisons. We then examine the effects of multimodal training and boundary supervision through ablation studies (\cref{sec:ablations}), followed by qualitative results and downstream applications.

\subsection{Experimental Setup}
\label{sec:setup}

\paragraph{Training data and augmentation.}
We train RGBX-SR on synthetic 4K renderings with HR albedo, depth, irradiance, and surface normal supervision. To account for both realistic prediction errors and diverse degradations, we combine native RGB$\leftrightarrow$X~\cite{zeng2024rgbx} predictions from 24,546 frames (probability $0.3$) with synthetically degraded intrinsic maps (probability $0.7$). Synthetic LR inputs are generated using log-uniform downsampling factors in $[2,16]$, area or nearest-neighbor resampling (probabilities $0.6/0.4$), and Gaussian blur with $\sigma\in[0,3]$. Since downsampling and blur alone do not capture structural errors in predicted intrinsics, we additionally apply smooth spatial warps of up to 12 pixels (probability $0.3$), with regional scale and offset perturbations applied within this augmentation (probability $0.5$). Additive noise $\in[0,0.1]$ and bias $\in[-0.05,0.05]$ are applied with probability $0.15$.

To vary structure size while retaining native-resolution examples, we sample log-uniform crop side lengths from approximately 1024 to 2160 pixels and resize them to $1024^2$, with a $0.35$ probability of native-scale cropping. RGB images are antialiased, while HR intrinsic targets use nearest-neighbor resizing. Horizontal and vertical flips are each applied with probability $0.5$, with normal components transformed accordingly. RGB photometric augmentation (probability $0.2$) varies brightness, contrast, and channel gains, with mild noise and occasional blur. RGB conditioning is independently dropped with probability $0.1$. For relative disparity, we perturb the LR scale and shift within $[0.7,1.4]$ and $[-0.2,0.2]$, respectively, while preserving the valid range, and align HR supervision to the LR estimate using a scale-and-shift fit. This keeps training focused on structural correction rather than differences in relative-depth scale. For implementation details, see \cref{sup:implementation}.

\paragraph{Evaluation data and model selection.}
\label{sec:evaluation}
We test our method using 100 rendered images at resolutions
between 2K and 8K, covering indoor and outdoor environments, synthetic characters, and human faces, with high-resolution ground-truth intrinsic maps. 
The images were rendered using Blender and Unreal Engine and do not share scenes 
or assets with the training set. A separate scene-disjoint validation split is
used for checkpoint selection and baseline settings; the held-out test
set is not used for tuning. Only 80 images have GT irradiance.
We show examples of the test set in the supplementary material. 

\begin{figure*}[htb!]
    \centering
    \includegraphics[width=\textwidth]{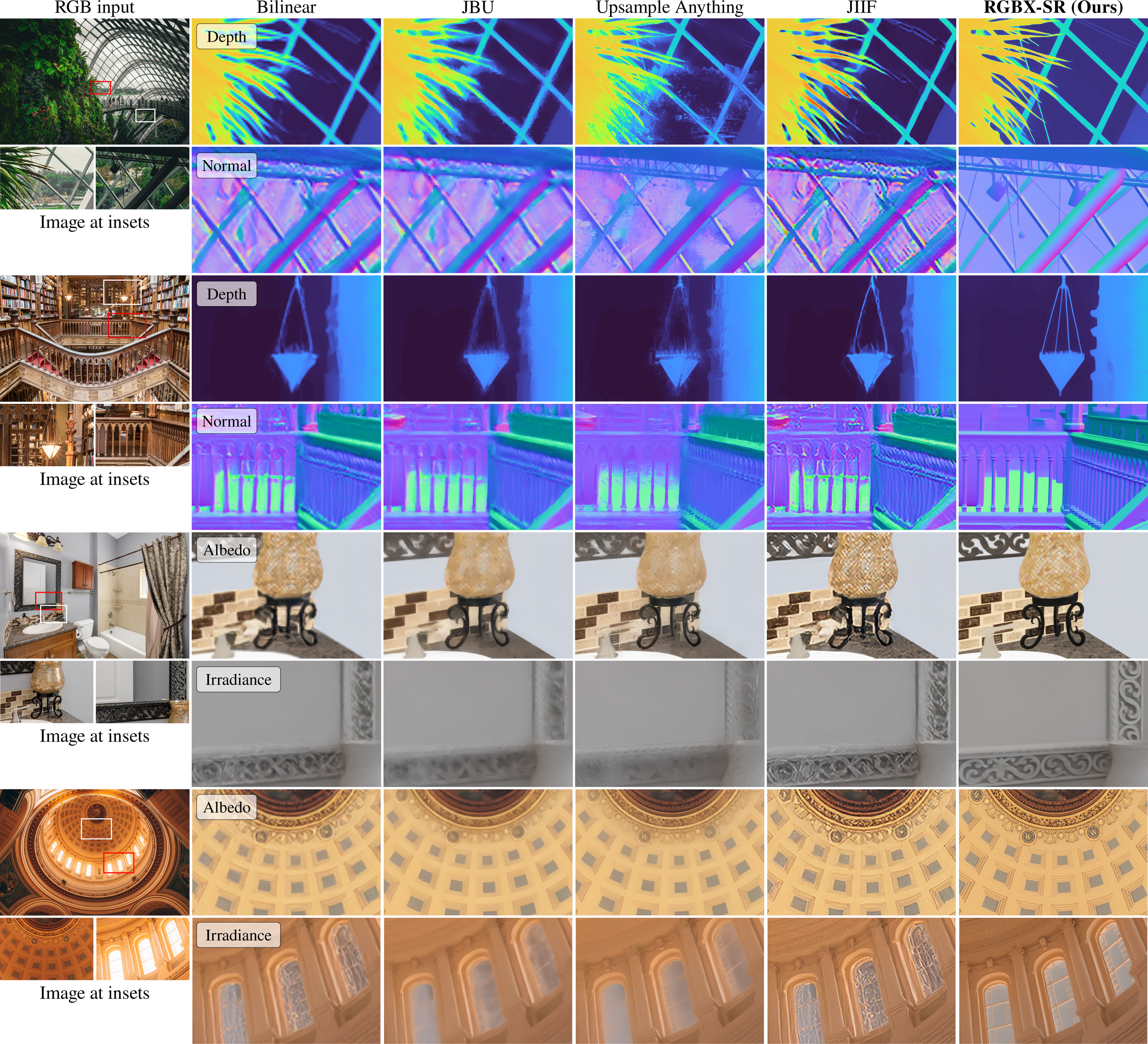}
    \vspace{-6mm}
    \caption{\textbf{Qualitative comparison.} We evaluate our method on in-the-wild images and compare against the learning-free baseline Joint Bilateral Upsampling (JBU) \cite{kopf2007joint} and the learned general-purpose baselines Upsample Anything \cite{seo2026upsample} and JIIF \cite{tang2021jiif}. We show two examples of geometry refinement (normals and depth) in the top rows, and two examples of appearance refinement (albedo and irradiance) in the bottom rows. All methods receive the same low-resolution RGBX base estimates. All images are 4,096px on the long edge.}
    \vspace{-3mm}
    \label{fig:qualitative}
\end{figure*}

\paragraph{Inputs, baselines, and metrics.}
To evaluate generalization across upstream intrinsic estimators, we use LR predictions from multiple pretrained models: Depth Pro~\cite{bochkovskii2025depthpro}, DA3Mono~\cite{lin2025depthanything3}, and Marigold V2~\cite{pavlovic2026marigoldv2} for depth; NormalCrafter~\cite{bin2025normalcrafter}, Marigold V1.1~\cite{ke2025marigoldvision}, and Marigold V2 for surface normals; Marigold V2 for albedo; and RGB$\leftrightarrow$X~\cite{zeng2024rgbx} for irradiance. We apply the same RGBX-SR model to these predictions without estimator-specific fine-tuning.

We compare RGBX-SR with RGB-guided upsampling methods, using bilinear upsampling as the only unguided baseline. Classical guided methods include Guided Filtering~\cite{he2010guided} and Joint Bilateral Upsampling (JBU)~\cite{kopf2007joint}, whose parameters are tuned per modality on the training data. Learning-based guided methods include AnyUp~\cite{wimmer2026anyup}, DKN/FDKN~\cite{kim2021dkn}, Deep Guided Filter~\cite{wu2018dgf}, and JIIF~\cite{tang2021jiif}, along with test-time optimization methods PixTransform~\cite{delutio2019pixtransform} and Upsample Anything~\cite{seo2026upsample}. Depth-specific guided methods include DADA~\cite{metzger2023dada}, DORNet~\cite{wang2025dornet}, DuCos~\cite{yan2025ducos}, NAIMA~\cite{nasir2026naima}, Prior Depth Anything~\cite{wang2026PDA}, and SGNet~\cite{wang2024sgnet}. We use the authors' released pretrained checkpoints without additional fine-tuning. For each upstream estimator, all applicable methods are evaluated using the same LR predictions and HR RGB guidance. 
We report general guided upsampling methods in \cref{tab:upsampling-main} and depth-specific methods separately in \cref{tab:upsampling-depth} to save space.

Depth, albedo, and irradiance are evaluated using PSNR, while surface normals use mean angular error after camera-space conversion and unit normalization. For depth, we align HR ground-truth disparity to each upstream estimator using a scale-and-shift fit. Regions with ambiguous or invalid predictions, such as sky normals and infinite-depth areas, are excluded consistently across methods.

\subsection{Results}
\label{sec:results}

\paragraph{Quantitative results.}
As shown in \cref{tab:upsampling-main}, RGBX-SR achieves strong reconstruction performance across all four intrinsic modalities, obtaining the best results in seven of the eight evaluation settings and ranking second in the remaining one. Notably, the same model generalizes across different upstream estimators without additional fine-tuning. For depth, RGBX-SR improves PSNR over bilinear upsampling by 0.375, 0.583, and 0.729 dB on predictions from Depth Pro, DA3Mono, and Marigold V2, respectively, demonstrating consistent refinement across different input sources. Furthermore, despite being trained jointly across four modalities, RGBX-SR outperforms specialized guided depth super-resolution methods across all three depth estimators in \cref{tab:upsampling-depth}. These findings suggest that jointly learning multiple intrinsic modalities does not compromise reconstruction accuracy and can remain competitive with methods specialized for a single modality.

\paragraph{Qualitative results.}
The comparisons in \cref{fig:intro,fig:qualitative} demonstrate the advantages of RGBX-SR across all intrinsic modalities, particularly in recovering sharp boundaries and fine structures. In the surface normal example in \cref{fig:qualitative}, competing guided upsampling methods retain or amplify structural distortions and artifacts from the LR prediction, while RGBX-SR recovers straighter architectural boundaries and more consistent surface orientations. In the depth example, existing methods either smooth out thin structures or introduce noisy details, whereas our method recovers finer geometry with cleaner object boundaries. Similar improvements appear in albedo and irradiance, where RGBX-SR restores material and illumination details while reducing artifacts present in the upstream predictions. These results highlight that RGBX-SR performs both super-resolution and restoration, correcting existing prediction errors rather than merely increasing spatial resolution.

These comparisons highlight the importance of modality-aware RGB guidance. As illustrated in \cref{fig:boundary}, RGB edges do not necessarily correspond to boundaries in every intrinsic modality. Conventional guided upsampling methods can introduce irrelevant RGB details or amplify LR prediction errors, leading to inaccurate or noisy boundaries. In contrast, RGBX-SR better recovers structures relevant to the target modality while suppressing unrelated details. This is consistent with our joint boundary supervision, which encourages the model to distinguish geometric, material, and illumination boundaries rather than treating all RGB edges equally. More qualitative comparisons are provided in the supplementary material.

\begin{figure}
    \centering
    \includegraphics{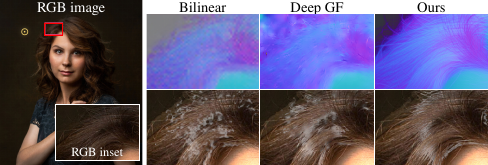}
    \vspace{-6mm}
    \caption{\textbf{Relighting.} We use upsampled normal maps (top row) to drive a screen-space relighting shader. The bottom rows show the relit insets: our fine-granular normals reflect the hair's detail well and achieve the most natural relighting results. The yellow dot in the image denotes the point light's position.}
    \label{fig:relighting}
\end{figure}

\subsection{Ablation Studies}
\label{sec:ablations}
We investigate the effects of multimodal training and joint boundary supervision in \cref{tab:ablations}. We compare four independently trained unimodal specialists, a shared multimodal model without boundary supervision, and our full model with boundary supervision. All variants use the same pretrained initialization, LR input mixture, augmentations, and two-stage training procedure. We evaluate reconstruction accuracy using PSNR for depth, albedo, and irradiance, and mean angular error for surface normals. To assess structural fidelity, we additionally report depth boundary error (DBE-A) and gradient mean absolute error (Gradient MAE).

\paragraph{Effect of multimodal training.}
As shown in \cref{tab:ablations}, multimodal training without boundary supervision improves reconstruction accuracy over unimodal specialists across all four modalities. Depth PSNR increases from 25.975 to 26.104 dB, normal angular error decreases from 12.885 to 12.594 degrees, and irradiance PSNR improves from 27.051 to 27.434 dB. These results suggest that sharing representations across related intrinsic tasks benefits reconstruction, even though each forward pass processes only one modality. Importantly, this improvement is achieved with a single shared model rather than four separate specialists.

\paragraph{Effect of boundary supervision.}

Adding joint boundary supervision improves structural fidelity across all four modalities. Depth DBE-A decreases from 1.075 to 0.952 pixels, while Gradient MAE decreases for normals, albedo, and irradiance. Although some global metrics, including depth and irradiance PSNR, slightly decrease, overall reconstruction accuracy remains comparable to the model without boundary supervision. This suggests that boundary supervision primarily improves local structural accuracy rather than pixel-wise reconstruction. Since boundaries occupy a small fraction of image pixels, these improvements may have limited impact on global metrics despite their visual importance. The qualitative comparisons in \cref{fig:intro,fig:qualitative} further illustrate the sharper boundaries and fine structures recovered by our model.

\begin{figure}
    \centering
    \includegraphics[width=\linewidth]{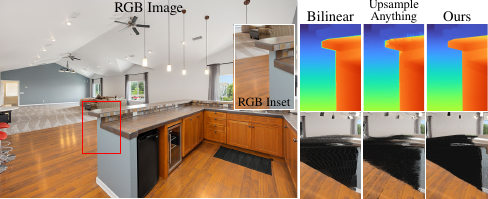}
    \vspace{-6mm}
    \caption{\textbf{Geometry.} We lift the refined depth predictions (top row) to 3D and inspect the resulting pointcloud from a new angle. Our sharper depth yields notably less floaters in the disoccluded regions. Best viewed zoomed-in.}
    \label{fig:geometry}
\end{figure}

\subsection{Applications}
We demonstrate the benefits of high-resolution intrinsic predictions in relighting and 3D geometry reconstruction. As shown in \cref{fig:relighting}, refined surface normals produce more detailed relighting with fewer artifacts. Similarly, refined depth maps yield cleaner 3D geometry with fewer artifacts in disoccluded regions (\cref{fig:geometry}).

\section{Conclusion}
We presented RGBX-SR, an RGB-guided super-resolution framework for albedo, depth, irradiance, and surface normals. To address the mismatch between RGB and intrinsic boundaries, we combine shared multimodal learning and joint boundary supervision with two-stage generative prior adaptation and LR-anchored refinement. Our approach recovers fine details while correcting structural errors in existing intrinsic predictions. Experiments demonstrate strong reconstruction performance across all four modalities and generalization across different upstream estimators.

\clearpage
\section*{LLM Usage Statement}
We used LLMs for grammar correction and to rewrite and polish parts of the manuscript, as well as to draft some of the figures and gather metrics for entries into the tables.
LLMs also assisted with writing code, designing and conducting experiments. All LLM outputs were reviewed by the authors, who verified their correctness and revised them where necessary. The authors take full responsibility for the content of this paper.

\clearpage
\hypersetup{pageanchor=false}
\setcounter{page}{1}
\backrefsetup{disable}
\maketitlesupplementary

This supplement follows the main paper's progression from method and
evaluation details to results and ablations.
\Cref{sup:implementation} provides training details and inference
protocols for our method and the baselines.
\Cref{sup:dataset-examples} presents representative RGB images and
their ground-truth intrinsic maps, followed by additional quantitative
metrics in \cref{sup:full-comparison} and qualitative auxiliary-boundary
predictions in \cref{sup:typed-boundaries}.
Finally, \cref{sup:training-schedule,sup:lr-attenuation} examine training
schedules and sensitivity to progressively attenuated LR inputs.

\section{Implementation Details}
\label{sup:implementation}

\subsection{Training}

We encode images using the VAE posterior mode and cache the fixed
modality-prompt embeddings. The transformer is fine-tuned using AdamW
with $\beta=(0.9,0.99)$, no weight decay, and bfloat16 mixed precision.
The runs use a learning rate of $2\times10^{-5}$, with 300
warmup updates in Stage 1 and 50 in Stage 2, followed by a constant
rate. They use 20,000 flow-matching updates and 6,000 one-step updates,
resetting the optimizer between stages. A joint minibatch contains one
frame per GPU, yielding four modality-specific training pairs.
We use $\lambda_{\mathrm{lat}}=0.1$,
$\lambda_{\mathrm{pix}}=\lambda_{\mathrm{grad}}=1$,
$\lambda_e=4$ in Stage 2, and $\lambda_B=0.03$ in both stages.
Boundary losses use pixels valid across all four modalities, excluding
an 18-pixel neighborhood of invalid regions. The BCE foreground weight
is the background-to-boundary mass ratio, clipped to $[1,20]$, and the
Dice smoothing constant is $\delta=1$. The reconstruction edge band
$A_p$ thresholds the channel-averaged HR gradient at $0.02$ and uses a
$9\times9$ max-pooling window. 

\subsection{Inference}
\label{sup:inference}

\paragraph{Shared inputs and outputs.}
The following protocols cover every method in
\cref{tab:upsampling-main,tab:upsampling-depth}.
Guided methods receive the same upstream LR prediction and the corresponding
RGB image. Predictions are returned at the original RGB image
dimensions. Released model weights remain fixed, without fine-tuning on
our data; the exceptions are the explicitly per-image fitting procedures
of PixTransform and Upsample Anything, which use only the available inputs.
Methods that accept one scalar channel are applied separately to each
component of three-channel intrinsic maps. We retain the authors' input
normalization and RGB channel order. Display contrast is not adjusted
separately for each method.

Where a method requires a particular enlargement factor, we resize the
RGB guide to its supported dimensions while retaining the original LR
samples. RGB resizing uses antialiased bicubic interpolation; the returned
floating-point prediction is resized to the original image dimensions
using antialiased bilinear interpolation. This is a method-specific size
adaptation, not a common 4K resolution ceiling.

\paragraph{RGBX-SR (Ours).}
We bilinearly enlarge the requested LR intrinsic to the RGB image size,
pad the image edges to a multiple of 16, and encode the RGB and LR maps
using the deterministic VAE encoding. The modality prompt selects albedo, depth, irradiance, or normals. Starting from the LR representation,
we apply one transformer correction at the fixed one-step setting
$t=1$, then decode and remove the padding. No random initialization,
iterative sampling, extra guidance passes, or boundary inputs are used.
The decoded depth channels are averaged; other modalities retain their
three channels. Beyond a 4096-pixel long side, VAE encoding and decoding
use 4096-pixel blocks with 25\% overlap. The transformer still processes
the complete image representation in one pass.

A small warm-run check of the two-stage model, gives roughly 8s per modality
(on the order of 10s) for a $3840\times2160$ image on one NVIDIA A100
80\,GB GPU in bfloat16 at batch size one. This includes LR enlargement,
RGB/LR VAE encoding, one transformer correction, and decoding, but excludes
model loading, upstream RGBX prediction, and file I/O.

\subsubsection{General upsampling methods}

\paragraph{Bilinear.}
We resize the LR map directly to the RGB image dimensions using bilinear
interpolation. This baseline does not use the RGB guide.

\paragraph{Guided Filtering.}
We first bilinearly enlarge the LR map, then apply the guided filter using
a grayscale version of the HR RGB image. The window radius and
regularization strength are fixed per modality, using the training-set
tuning described in \cref{sec:setup}. For depth, normals, albedo, and
irradiance, respectively, the radii are $5,3,5,7$ pixels and the
regularization values are
$3.1623\times10^{-5}$, $4.2170\times10^{-6}$,
$3.1623\times10^{-6}$, and $2.3714\times10^{-5}$.
These values use guides in $[0,1]$ and are not retuned on the test images.

\paragraph{Joint Bilateral Upsampling (JBU).}
We bilinearly enlarge the LR map and filter it using the color RGB guide.
The window is $33\times33$ pixels. The spatial widths, in output pixels,
are $11.314,5.6569,16,8$ for depth, normals, albedo, and irradiance;
the corresponding color tolerances are
$0.033636,0.016818,0.023784,0.047568$ for RGB values in $[0,1]$.
As with Guided Filtering, these are fixed training-set choices.

\paragraph{AnyUp.}
We use the authors' paper checkpoint with their local-attention
implementation (NATTEN). It requires integer enlargement factors, so we
choose the nearest positive integer to the image-width-to-LR-width ratio
and resize the RGB guide to that factor times the LR height and width.
The LR values are unchanged, and the result is resized back to the
original image dimensions. Large working images are processed in
$2048\times2048$ blocks with 256-pixel overlap, blending their edges.

\paragraph{DKN.}
We use the released DKN 8$\times$ checkpoint. Its input intrinsic is
bicubically enlarged to the RGB image dimensions before prediction.
Each scalar channel is processed separately. Large working images use
$2048\times2048$ blocks with 256-pixel overlap and blended edges.

\paragraph{FDKN.}
We use the separate released FDKN 8$\times$ checkpoint, with the same
input enlargement, channel handling, and large-image processing as DKN.

\paragraph{Deep Guided Filter.}
We use the authors' analytical guided-filter implementation,
\texttt{FastGuidedFilter}, to upsample the LR signal using RGB guidance.
It receives the original LR signal and grayscale RGB guides at both LR
and HR sizes. We use radius 1 and regularization $10^{-4}$; no checkpoint
or per-image optimization is required.

We also tested the frozen \texttt{ConvGuidedFilter} component of the
authors' FiveK photo-enhancement checkpoint
(\texttt{auto\_ps/conv\_hr\_net\_latest.pth}), supplying RGB guides and
native LR intrinsics while bypassing the RGB-editing predictor without
intrinsic-task fine-tuning. Each scalar component is
repeated to three channels and the outputs averaged.
In a separate frozen 100-image transfer check (80 irradiance cases),
this component performed worse than \texttt{FastGuidedFilter} in all
eight primary and 33 supplementary metric/source comparisons.
This checkpoint-specific result motivates retaining the analytical
method in the tables; it does not establish a general disadvantage for
neural guided filtering.

\paragraph{JIIF.}
We use the released 4$\times$ checkpoint without fine-tuning.
The network predicts at the requested HR pixel locations from the
original LR map and RGB guide, adding its bicubic LR estimate.
Output pixels are evaluated in batches of 4096. For large images, RGB
features are computed in horizontal strips with enough neighboring
pixels to avoid artificial strip boundaries; the complete image is
still predicted.

\paragraph{PixTransform.}
A small network is fitted separately for each image and scalar channel,
using RGB color and pixel position as inputs. Its average prediction
over each LR pixel's image footprint is trained to match that LR value,
without ground truth. We use the authors' Adam settings: learning rate
$10^{-3}$, batch size 32, a 32,768-update budget rounded to complete
passes through the LR pixels, and random seed 0. If an LR map is too
large to complete one such pass within the budget, we perform the
budgeted updates rather than skip fitting. We use the same integer-size adaptation as AnyUp and
restore the input signal's mean and scale after prediction.

\paragraph{Upsample Anything.}
Filter parameters are fitted by reconstructing each RGB guide channel
from its downsampled version for 51 optimization updates, using Adam
with learning rate 0.1. The resulting filter is then applied to the
corresponding LR intrinsic channel; intrinsic ground truth is never used.
We use the same integer-size adaptation as AnyUp. Computation is divided
into approximately 512-pixel output blocks with the required surrounding
input pixels retained, but filter parameters are shared across the
whole image rather than refitted for each block.

\subsubsection{Depth-specific guided SR}

These methods receive only the depth estimator's LR prediction and RGB.
Depth inputs are relative disparity, not distances in meters.
We use the released 4$\times$ models where applicable. To evaluate all
six methods at a common 4$\times$ ratio, we resize the RGB guide to
$4H\times4W$, where $H\times W$ is the native LR prediction size.
After inference, we resize the predicted map to the original RGB image
dimensions for evaluation.

The depth information always comes from the native LR prediction.
When a method requires an enlarged LR input, we interpolate that same
prediction as described below. The depth/disparity value conversions
specified below are fixed preprocessing steps and do not use ground
truth.

\paragraph{DADA.}
We use the released NYUv2 4$\times$ checkpoint with its UNet guide network
and the authors' evaluation diffusion procedure, initialized with their
masked bicubic estimate. To match its positive input-value range, we
map disparity $d\in[0,1]$ to $0.5+4d$ and undo that conversion on the
output. Large working images use $2048\times2048$ blocks with 256-pixel
overlap and blended edges.

\paragraph{DORNet.}
We use the released NYUv2 4$\times$ checkpoint, providing the RGB guide
and the LR disparity bicubically enlarged to the working RGB size.
Images larger than one block use $1536\times1536$ blocks with 192-pixel
overlap and blended edges.

\paragraph{DuCos.}
We use the released checkpoint with its Depth Anything V2 Small image
encoder and the authors' 18-step propagation procedure. The LR disparity
is bicubically enlarged to the working RGB size before prediction.
Large images use $1536\times1536$ blocks with 192-pixel overlap and
blended edges.

\paragraph{NAIMA.}
We use the released 4$\times$ checkpoint with the original LR map.
Inputs are padded at their edges to satisfy the network's size
requirements, and this padding is removed from the output.
Working images larger than $3840\times2160$ pixels in area use
$2048\times2048$ blocks with 256-pixel overlap and blended edges.

\paragraph{Prior Depth Anything.}
We use the authors' version 1.1 with the ViT-B frozen and conditioned
models, following their LR-prior inference path. Because this method
expects positive depth rather than disparity, we supply $1/(d+0.05)$
and invert the conversion after prediction. The native LR samples are
used as the prior; the model performs its own coarse and refinement
stages without test-set ground truth.

\paragraph{SGNet.}
We use the released 4$\times$ checkpoint, its 48-feature configuration,
and the original LR disparity. Large images use $1536\times1536$ blocks
with 192-pixel overlap and blended edges.

\twocolumn[{
\begin{minipage}{\textwidth}
\section{Representative Dataset Examples}
\label{sup:dataset-examples}
\begin{multicols}{2}
\Cref{fig:dataset-examples-1,fig:dataset-examples-2} illustrate appearance,
illumination, and geometry in the five dataset families. We show two
representative examples per family, selected for readable composition
and material diversity. The quantitative cohort and evaluation protocol
are unchanged.
\end{multicols}
\centering
\includegraphics[width=\textwidth,height=.69\textheight,keepaspectratio]{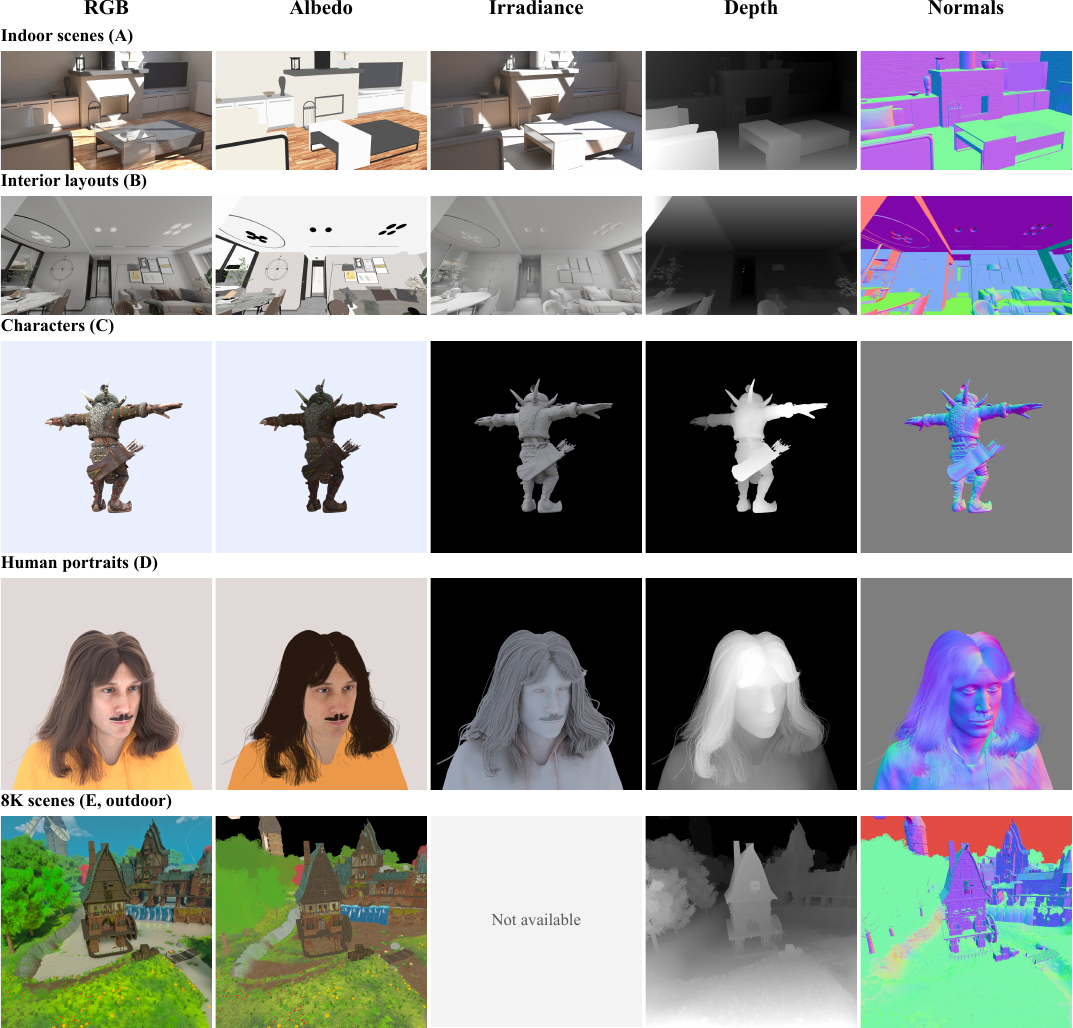}
\captionof{figure}{\textbf{Representative dataset examples (1/2).}
Each row pairs an RGB image with ground-truth albedo, irradiance, relative
depth, and surface-normal maps from the same frame. Rows follow the dataset
families used in \cref{tab:upsampling-main}: indoor scenes (A), interior
layouts (B), characters (C), human portraits (D), and native-8K scenes (E).
Full frames are resized with their aspect ratios preserved.
Albedo and irradiance retain their dataset-provided display encodings;
normals are displayed without additional vector renormalization.
Depth is near-bright, with per-image positive affine contrast scaling for
display only. Unreal does not provide irradiance ground truth, so those
cells are marked ``Not available.''}
\label{fig:dataset-examples-1}
\end{minipage}
}]

\twocolumn[{
\begin{minipage}{\textwidth}
\centering
\includegraphics[width=\textwidth]{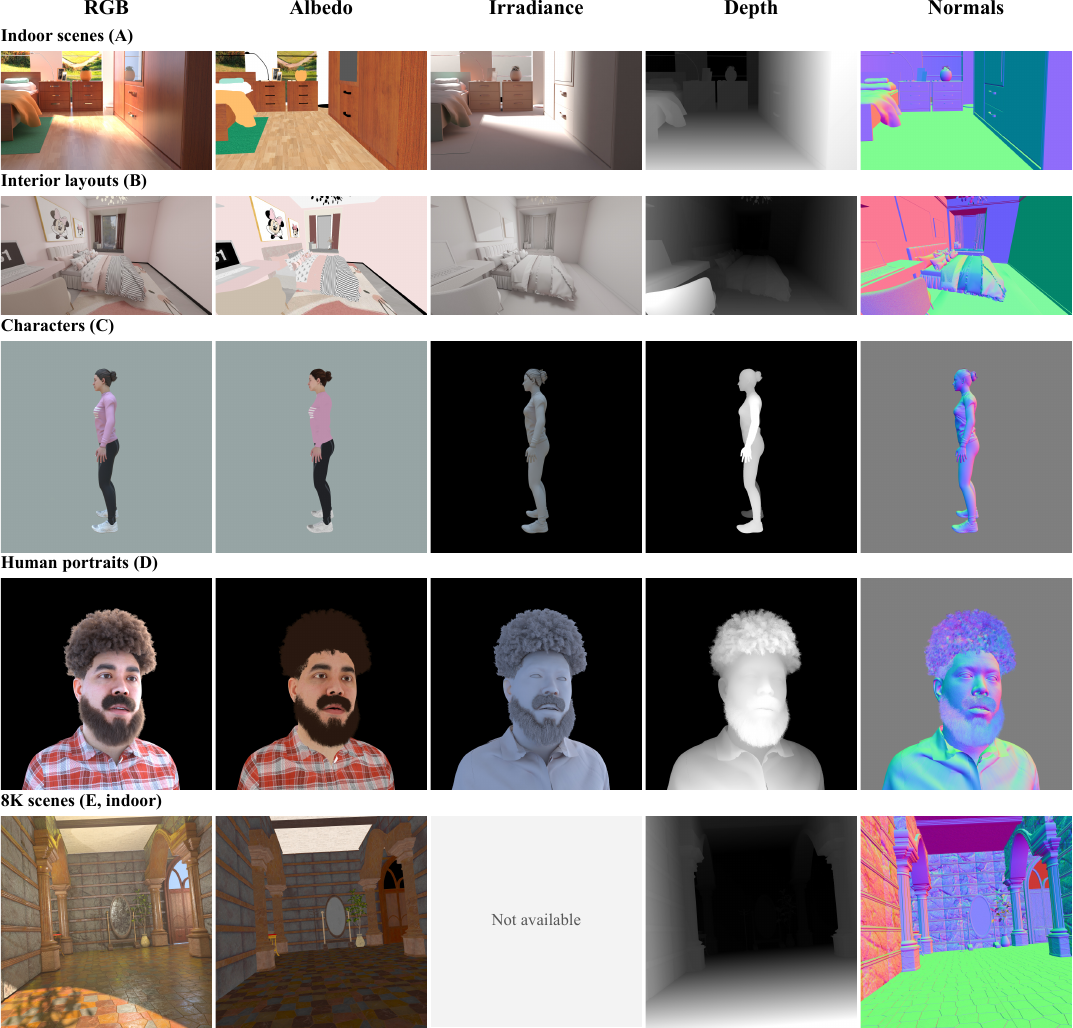}
\captionof{figure}{\textbf{Representative dataset examples (2/2).}
A second example from each dataset family, with the same column order
and visualization conventions as \cref{fig:dataset-examples-1}.
The native-8K family includes an outdoor scene in the first figure and
an indoor scene here. These are dataset ground-truth maps, not model
predictions.}
\label{fig:dataset-examples-2}
\end{minipage}
}]

\twocolumn[{
\begin{minipage}{\textwidth}
\section{Full Quantitative Comparison}
\label{sup:full-comparison}
\begin{multicols}{2}
We expand the main paper's \cref{tab:upsampling-main} with the omitted metrics,
retaining exactly its upsamplers, source estimators, and frozen evaluation cohort.
Depth, normals, and albedo use 100 images, including 20 native 8K frames;
irradiance uses the 80 images with ground truth.
All scores retain GT-normal surface support, reviewed sky exclusion,
and the frozen per-source GT-to-native-LR calibration.
Full-image scores are image-averaged; edge PSNR averages the eligible
edge-crop scores. Bold and underlined entries mark the best and
second-best distinct values at the displayed precision, including ties.
\end{multicols}
\end{minipage}
\par\vspace{0.5em}

\begin{minipage}{\textwidth}
\centering
\captionof{table}{\textbf{Full Table 1 metrics: depth.} PSNR, $\Delta$PSNR, edge PSNR, and SSI-PSNR are in dB; DBE-A is boundary accuracy in pixels. $\Delta$PSNR is relative to bilinear. Primary PSNR, SSIM, and edge PSNR use the fixed native-input gauge, without output-specific fitting. Secondary SSI-PSNR separately fits a positive scale and shift to each prediction and must not be substituted for the primary PSNR. DBE-A averages cases with defined depth edges.}
\label{tab:comparison-full-depth}
\footnotesize
\setlength{\tabcolsep}{3pt}
\renewcommand{\arraystretch}{1.08}
\begin{tabular*}{\textwidth}{@{\extracolsep{\fill}}lrrrrrr@{}}
\toprule
Upsampler & PSNR $\uparrow$ & $\Delta$PSNR $\uparrow$ & SSIM $\uparrow$ & Edge PSNR $\uparrow$ & DBE-A $\downarrow$ & SSI-PSNR $\uparrow$ \\
\midrule
\multicolumn{7}{@{}l}{\textit{DepthPro, $n=100$}} \\
\addlinespace[2pt]
Bilinear (LR) & \underline{27.050} & \underline{0.000} & 0.9460 & 28.086 & 1.370 & 29.273 \\
Guided Filtering~\cite{he2010guided} & 26.938 & -0.112 & 0.9436 & 28.000 & 1.448 & 29.240 \\
JBU~\cite{kopf2007joint} & 26.987 & -0.063 & 0.9451 & 28.067 & \underline{1.184} & 29.282 \\
AnyUp~\cite{wimmer2026anyup} & 25.929 & -1.121 & 0.9311 & 26.315 & 1.818 & 27.587 \\
DKN~\cite{kim2021dkn} & 26.375 & -0.675 & 0.9419 & 27.451 & 1.240 & 28.763 \\
FDKN~\cite{kim2021dkn} & 26.254 & -0.796 & 0.9381 & 27.256 & 1.404 & 28.639 \\
Deep Guided Filter~\cite{wu2018dgf} & 26.978 & -0.072 & \underline{0.9469} & \underline{28.103} & 1.250 & \underline{29.293} \\
JIIF~\cite{tang2021jiif} & 26.856 & -0.194 & 0.9464 & 28.003 & 1.263 & 29.201 \\
PixTransform~\cite{delutio2019pixtransform} & 25.847 & -1.203 & 0.9266 & 26.086 & 2.500 & 27.608 \\
Upsample Anything~\cite{seo2026upsample} & 26.960 & -0.090 & 0.9453 & 28.017 & 1.324 & 29.234 \\
\textbf{RGBX-SR (Ours)} & \textbf{27.425} & \textbf{0.375} & \textbf{0.9543} & \textbf{28.948} & \textbf{1.023} & \textbf{29.542} \\
\midrule
\multicolumn{7}{@{}l}{\textit{DA3Mono, $n=100$}} \\
\addlinespace[2pt]
Bilinear (LR) & 22.725 & 0.000 & \underline{0.9090} & 25.142 & 3.975 & 24.248 \\
Guided Filtering~\cite{he2010guided} & 22.927 & 0.202 & 0.9083 & 25.379 & 2.643 & 24.449 \\
JBU~\cite{kopf2007joint} & 22.975 & 0.250 & 0.9075 & 25.480 & 2.264 & 24.501 \\
AnyUp~\cite{wimmer2026anyup} & 22.988 & 0.263 & 0.8792 & 24.655 & 2.071 & 24.187 \\
DKN~\cite{kim2021dkn} & 22.462 & -0.263 & 0.9037 & 24.861 & 2.831 & 24.016 \\
FDKN~\cite{kim2021dkn} & 22.461 & -0.264 & 0.9012 & 24.842 & 3.010 & 24.013 \\
Deep Guided Filter~\cite{wu2018dgf} & 22.936 & 0.211 & 0.9085 & 25.429 & 2.208 & 24.467 \\
JIIF~\cite{tang2021jiif} & 22.501 & -0.225 & 0.9075 & 24.835 & 3.020 & 24.051 \\
PixTransform~\cite{delutio2019pixtransform} & 22.470 & -0.255 & 0.8867 & 24.323 & 2.883 & 23.803 \\
Upsample Anything~\cite{seo2026upsample} & \underline{23.046} & \underline{0.321} & 0.9046 & \underline{25.500} & \underline{2.038} & \underline{24.549} \\
\textbf{RGBX-SR (Ours)} & \textbf{23.308} & \textbf{0.583} & \textbf{0.9110} & \textbf{25.944} & \textbf{1.600} & \textbf{24.763} \\
\midrule
\multicolumn{7}{@{}l}{\textit{Marigold V2, $n=100$}} \\
\addlinespace[2pt]
Bilinear (LR) & 26.201 & 0.000 & 0.9359 & 27.105 & 2.300 & 28.123 \\
Guided Filtering~\cite{he2010guided} & 26.538 & 0.337 & 0.9366 & 27.640 & 1.643 & 28.539 \\
JBU~\cite{kopf2007joint} & \underline{26.553} & \underline{0.352} & 0.9373 & 27.711 & \underline{1.511} & 28.560 \\
AnyUp~\cite{wimmer2026anyup} & 25.529 & -0.672 & 0.9218 & 26.149 & 1.839 & 27.092 \\
DKN~\cite{kim2021dkn} & 25.640 & -0.561 & 0.9293 & 26.454 & 2.210 & 27.661 \\
FDKN~\cite{kim2021dkn} & 25.425 & -0.776 & 0.9241 & 26.221 & 2.463 & 27.472 \\
Deep Guided Filter~\cite{wu2018dgf} & 26.433 & 0.232 & \underline{0.9376} & 27.521 & 1.713 & 28.441 \\
JIIF~\cite{tang2021jiif} & 25.671 & -0.531 & 0.9330 & 26.460 & 2.315 & 27.668 \\
PixTransform~\cite{delutio2019pixtransform} & 25.034 & -1.167 & 0.9166 & 25.465 & 2.361 & 26.789 \\
Upsample Anything~\cite{seo2026upsample} & 26.506 & 0.305 & 0.9369 & \underline{27.757} & 1.519 & \underline{28.591} \\
\textbf{RGBX-SR (Ours)} & \textbf{26.930} & \textbf{0.729} & \textbf{0.9476} & \textbf{28.431} & \textbf{1.219} & \textbf{28.827} \\
\bottomrule
\end{tabular*}
\end{minipage}

}]

\twocolumn[{

\begin{minipage}{\textwidth}
\centering
\captionof{table}{\textbf{Full Table 1 metrics: surface normals.} All angles are in degrees and each source uses the same 100 images. Mean and median denote image-averaged angular statistics, not a pooled pixel median. Gain is bilinear mean angular error minus the method's mean angular error; positive values indicate improvement. No output-specific normal rotation is fitted.}
\label{tab:comparison-full-normals}
\footnotesize
\setlength{\tabcolsep}{3pt}
\renewcommand{\arraystretch}{1.08}
\begin{tabular*}{\textwidth}{@{\extracolsep{\fill}}lrrrrrrrrr@{}}
\toprule
 & \multicolumn{3}{c}{NormalCrafter} & \multicolumn{3}{c}{Marigold V1.1} & \multicolumn{3}{c}{Marigold V2} \\
\cmidrule(lr){2-4}\cmidrule(lr){5-7}\cmidrule(lr){8-10}
Upsampler & Mean $^\circ\downarrow$ & Median $^\circ\downarrow$ & Gain $^\circ\uparrow$ & Mean $^\circ\downarrow$ & Median $^\circ\downarrow$ & Gain $^\circ\uparrow$ & Mean $^\circ\downarrow$ & Median $^\circ\downarrow$ & Gain $^\circ\uparrow$ \\
\midrule
Bilinear (LR) & 15.421 & 11.131 & 0.000 & 16.644 & 12.129 & 0.000 & 13.793 & 9.938 & 0.000 \\
Guided Filtering~\cite{he2010guided} & 15.447 & 11.176 & -0.025 & 16.614 & 12.132 & 0.030 & 13.631 & 9.924 & 0.162 \\
JBU~\cite{kopf2007joint} & 15.410 & 11.153 & 0.012 & \underline{16.568} & 12.108 & 0.075 & \underline{13.571} & \underline{9.884} & \underline{0.222} \\
AnyUp~\cite{wimmer2026anyup} & 18.720 & 13.787 & -3.299 & 19.421 & 14.271 & -2.777 & 17.575 & 12.832 & -3.782 \\
DKN~\cite{kim2021dkn} & 15.498 & 11.106 & -0.077 & 16.731 & 12.129 & -0.087 & 14.416 & 10.141 & -0.622 \\
FDKN~\cite{kim2021dkn} & 15.488 & 11.100 & -0.067 & 16.717 & 12.122 & -0.073 & 14.467 & 10.140 & -0.674 \\
Deep Guided Filter~\cite{wu2018dgf} & \underline{15.387} & 11.137 & \underline{0.034} & \underline{16.568} & \underline{12.104} & \underline{0.076} & 13.645 & 9.897 & 0.148 \\
JIIF~\cite{tang2021jiif} & 15.390 & \underline{11.096} & 0.031 & 16.717 & 12.162 & -0.074 & 13.993 & 9.963 & -0.200 \\
PixTransform~\cite{delutio2019pixtransform} & 19.059 & 13.523 & -3.637 & 19.787 & 14.311 & -3.144 & 18.114 & 12.769 & -4.321 \\
Upsample Anything~\cite{seo2026upsample} & 15.562 & 11.251 & -0.140 & 16.675 & 12.183 & -0.031 & 13.709 & 9.960 & 0.084 \\
\textbf{RGBX-SR (Ours)} & \textbf{14.833} & \textbf{10.872} & \textbf{0.589} & \textbf{14.688} & \textbf{10.906} & \textbf{1.956} & \textbf{13.288} & \textbf{9.757} & \textbf{0.505} \\
\bottomrule
\end{tabular*}
\end{minipage}

\par\vspace{1.5em}

\begin{minipage}{\textwidth}
\centering
\captionof{table}{\textbf{Full Table 1 metrics: appearance.} Albedo uses Marigold V2 inputs on 100 images; irradiance uses RGB$\leftrightarrow$X inputs on the 80 images with ground truth. PSNR and edge PSNR are in dB. Each source retains its fixed native-input target calibration.}
\label{tab:comparison-full-appearance}
\footnotesize
\setlength{\tabcolsep}{3pt}
\renewcommand{\arraystretch}{1.08}
\begin{tabular*}{\textwidth}{@{\extracolsep{\fill}}lrrrrrr@{}}
\toprule
 & \multicolumn{3}{c}{Albedo: Marigold V2, $n=100$} & \multicolumn{3}{c}{Irradiance: RGB$\leftrightarrow$X, $n=80$} \\
\cmidrule(lr){2-4}\cmidrule(lr){5-7}
Upsampler & PSNR $\uparrow$ & SSIM $\uparrow$ & Edge PSNR $\uparrow$ & PSNR $\uparrow$ & SSIM $\uparrow$ & Edge PSNR $\uparrow$ \\
\midrule
Bilinear (LR) & 22.902 & 0.8195 & 23.270 & \underline{27.398} & 0.9111 & 27.439 \\
Guided Filtering~\cite{he2010guided} & 23.247 & 0.8365 & 23.650 & 27.297 & 0.9264 & 27.546 \\
JBU~\cite{kopf2007joint} & 23.261 & 0.8371 & 23.704 & 27.394 & 0.9266 & \underline{27.592} \\
AnyUp~\cite{wimmer2026anyup} & \textbf{23.528} & 0.8362 & 23.686 & 26.724 & 0.9162 & 26.811 \\
DKN~\cite{kim2021dkn} & 22.208 & 0.8011 & 22.649 & 26.314 & 0.8893 & 26.217 \\
FDKN~\cite{kim2021dkn} & 22.127 & 0.7981 & 22.568 & 26.374 & 0.8889 & 26.254 \\
Deep Guided Filter~\cite{wu2018dgf} & 23.150 & 0.8322 & 23.608 & 27.328 & 0.9241 & 27.515 \\
JIIF~\cite{tang2021jiif} & 22.827 & 0.8202 & 23.277 & 27.201 & 0.8977 & 27.244 \\
PixTransform~\cite{delutio2019pixtransform} & 22.883 & 0.8282 & 23.424 & 26.434 & 0.9129 & 26.728 \\
Upsample Anything~\cite{seo2026upsample} & 23.338 & \underline{0.8389} & \underline{23.777} & 27.339 & \underline{0.9290} & 27.562 \\
\textbf{RGBX-SR (Ours)} & \underline{23.387} & \textbf{0.8519} & \textbf{24.173} & \textbf{27.818} & \textbf{0.9386} & \textbf{28.452} \\
\bottomrule
\end{tabular*}
\end{minipage}

}]

\twocolumn[{
\begin{minipage}{\textwidth}
\section{Predicted Typed Boundaries}
\label{sup:typed-boundaries}
\begin{multicols}{2}
\Cref{fig:typed-boundaries} shows the auxiliary boundary outputs of the
two-stage model on two photographs selected for visibly different
material, shadow, occlusion, and surface-crease structures.
These maps are predicted by the learned boundary heads, not obtained
by detecting edges in the reconstructed intrinsic maps.
Different types can share boundaries, and the intrinsic-derived
training targets are proxies rather than manual edge-cause annotations.
\end{multicols}
\centering
\includegraphics[width=\textwidth]{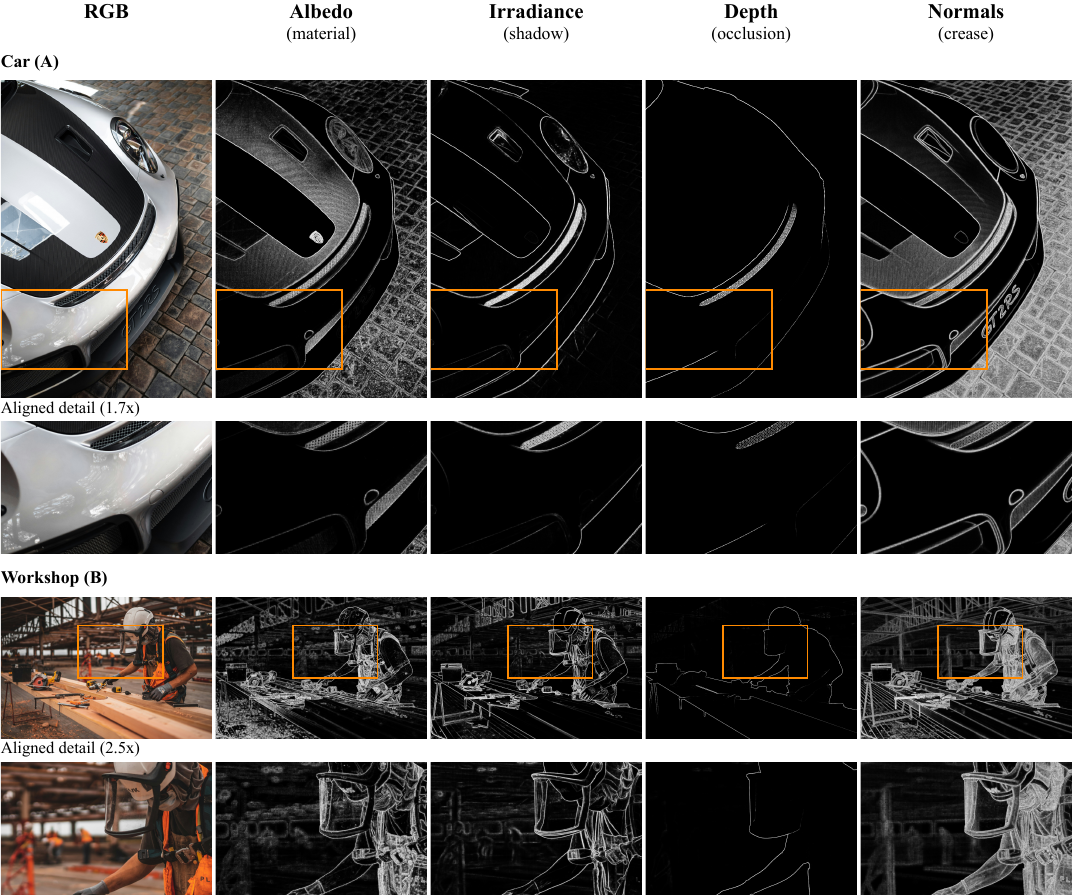}
\captionof{figure}{\textbf{Auxiliary typed-boundary predictions on two photographs.}
Columns show RGB and four modality-specific boundary maps from the
two-stage checkpoint. Each example pairs a full-frame view with an
aligned enlargement of the boxed region. All maps use a shared
black-to-white probability scale $[0,1]$, with max pooling only for
display reduction. Each map is the matching auxiliary head from its
own RGB+LR modality-conditioned pass, not an edge detector applied to
the SR image. These photographs have no ground-truth boundary labels;
shared boundaries between types are allowed.}
\label{fig:typed-boundaries}
\end{minipage}
}]

\twocolumn[{
\begin{minipage}{\textwidth}
\section{Training Schedule Comparison}
\label{sup:training-schedule}
\begin{multicols}{2}
\Cref{tab:supp-training-schedule} compares 26k flow-matching updates,
20k flow-matching updates followed by 6k deterministic one-step updates,
and 26k direct one-step updates. The direct schedule adapts the original
pretrained image backbone without an intrinsic flow-adaptation stage.
All three schedules preserve normal vector magnitudes and use the same
frozen ablation inputs and scoring protocol. As can be seen, fine-tuning
with just flow matching and one-step fine-tuning only both underperform
our two-stage approach.
\end{multicols}
\centering
\captionof{table}{\textbf{Training schedule comparison.}
All three runs use one four-modality model, RGB and own-modality LR conditioning
(no cross-modal inputs), and auxiliary boundary supervision with weight 0.03.
Normal vector magnitudes are preserved during training and inference.
The original frozen 4K RGBX-input cohort is the same as in \cref{tab:ablations}:
100 depth, 100 surface-normal, 100 albedo, and 80 irradiance images.
Scores average per-image metrics on the frozen GT-normal surface masks.
Dense depth metrics use per-prediction positive scale/shift alignment; DBE-A
averages pixel distances over the 97 images with defined GT depth edges.
All schedules use 26k task-specific training updates. Direct one-step
initializes from the original pretrained image backbone, without an
intrinsic flow-adaptation stage. Flow-only inference uses 20 Euler
steps from pure noise at $\sigma=1$, timestep shift 3, RGB guidance scale 1,
and seed 0; both one-step schedules use one deterministic transformer
forward from the LR latent at $\sigma=1$.
Inference compute is therefore not matched. Bold marks the best score.}
\label{tab:supp-training-schedule}
\vspace{0.2em}
\footnotesize
\setlength{\tabcolsep}{3pt}
\renewcommand{\arraystretch}{1.05}
\begin{tabular*}{\textwidth}{@{\extracolsep{\fill}}lrrrrrr@{}}
\toprule
\textbf{(a) Geometry} & \multicolumn{3}{c}{\textbf{Depth}}
& \multicolumn{3}{c}{\textbf{Surface normals}} \\
\cmidrule(lr){2-4}\cmidrule(l){5-7}
Training schedule & SSI-RMSE $\downarrow$ & PSNR $\uparrow$ & DBE-A $\downarrow$
& Mean $^\circ\downarrow$ & SSIM $\uparrow$ & Grad. MAE $\downarrow$ \\
\midrule
Flow only (26k) & 0.06009 & 25.424 & 1.260
& 16.064 & 0.7450 & 0.01714 \\
Direct one-step (26k) & 0.05656 & 26.027 & 1.119
& 13.057 & 0.8047 & 0.01265 \\
Flow (20k) + one-step (6k) & \textbf{0.05563} & \textbf{26.166} & \textbf{0.854}
& \textbf{12.506} & \textbf{0.8103} & \textbf{0.01264} \\
\midrule
\textbf{(b) Appearance} & \multicolumn{3}{c}{\textbf{Albedo}}
& \multicolumn{3}{c}{\textbf{Irradiance}} \\
\cmidrule(lr){2-4}\cmidrule(l){5-7}
Training schedule & PSNR $\uparrow$ & SSIM $\uparrow$ & Grad. MAE $\downarrow$
& PSNR $\uparrow$ & SSIM $\uparrow$ & Grad. MAE $\downarrow$ \\
\midrule
Flow only (26k) & 21.999 & 0.8654 & 0.00989
& 25.827 & 0.9118 & 0.00658 \\
Direct one-step (26k) & 23.327 & 0.8890 & 0.00793
& 26.840 & 0.9256 & 0.00556 \\
Flow (20k) + one-step (6k) & \textbf{23.561} & \textbf{0.8962} & \textbf{0.00752}
& \textbf{27.167} & \textbf{0.9311} & \textbf{0.00522} \\
\bottomrule
\end{tabular*}
\end{minipage}

\par\vspace{1em}
\begin{minipage}{\textwidth}
\section{Sensitivity to LR Signal Attenuation}
\label{sup:lr-attenuation}

\begin{multicols}{2}
Using our frozen checkpoint, we attenuate the native LR maps
of two real photographs while keeping the HR RGB guide unchanged:
\begin{equation}
    \begin{aligned}
        X_m^{(\alpha)}&=\alpha X_m+(1-\alpha)\mathbf{0},\\
        \alpha&\in\{1,0.75,0.5,0.25,0\}.
    \end{aligned}
\end{equation}
Here black is zero in the maps' $[0,1]$ image encoding, not a zero normal
vector or a zero latent. Blending precedes bilinear upsampling and VAE
encoding, changing both the LR condition and the LR-initialized flow
state. All modalities share fixed one-step inference settings.

\Cref{fig:lr-attenuation-indoor,fig:lr-attenuation-portrait} show that
predictions progressively darken with the corrupted LR input despite
the intact RGB guide. This shows that our method does reference the LR
information instead of directly learning intrinsic decomposition.
\end{multicols}
\end{minipage}
}]

\twocolumn[{
\begin{minipage}{\textwidth}
\centering
\includegraphics[width=\textwidth]{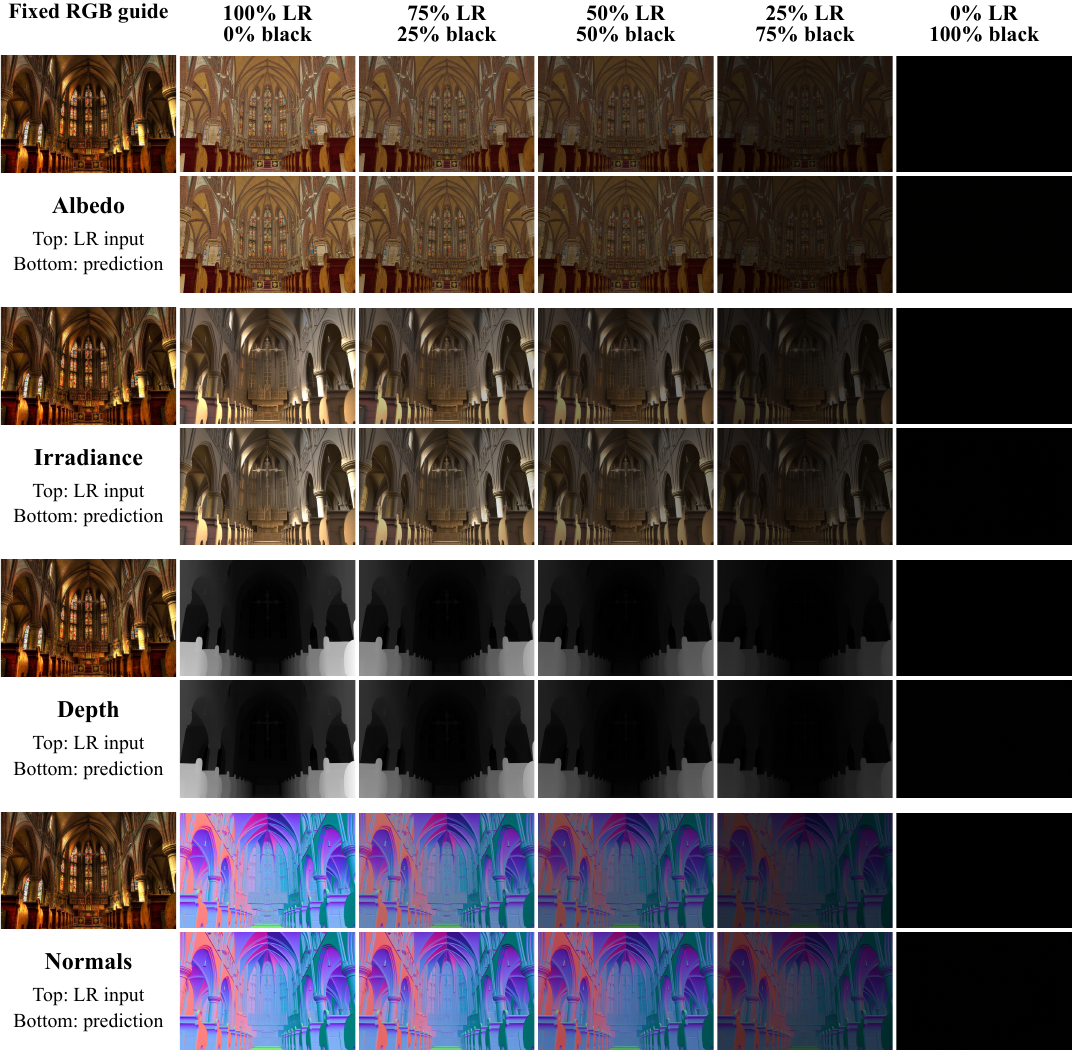}
\captionof{figure}{\textbf{Sensitivity to LR signal attenuation: indoor example.}
Columns retain 100\%, 75\%, 50\%, 25\%, and 0\% of the original LR signal,
respectively, blending the remainder with black. Within each modality,
the top row shows the native degraded LR map and the bottom row shows
our model's prediction. The RGB guide at left is identical
across levels and modalities. Full frames are resized only for display,
with a fixed value mapping and no per-panel contrast adjustment or
normal renormalization. Predictions were computed at $1280\times852$.}
\label{fig:lr-attenuation-indoor}
\end{minipage}
}]

\twocolumn[{
\begin{minipage}{\textwidth}
\centering
\includegraphics[width=\textwidth]{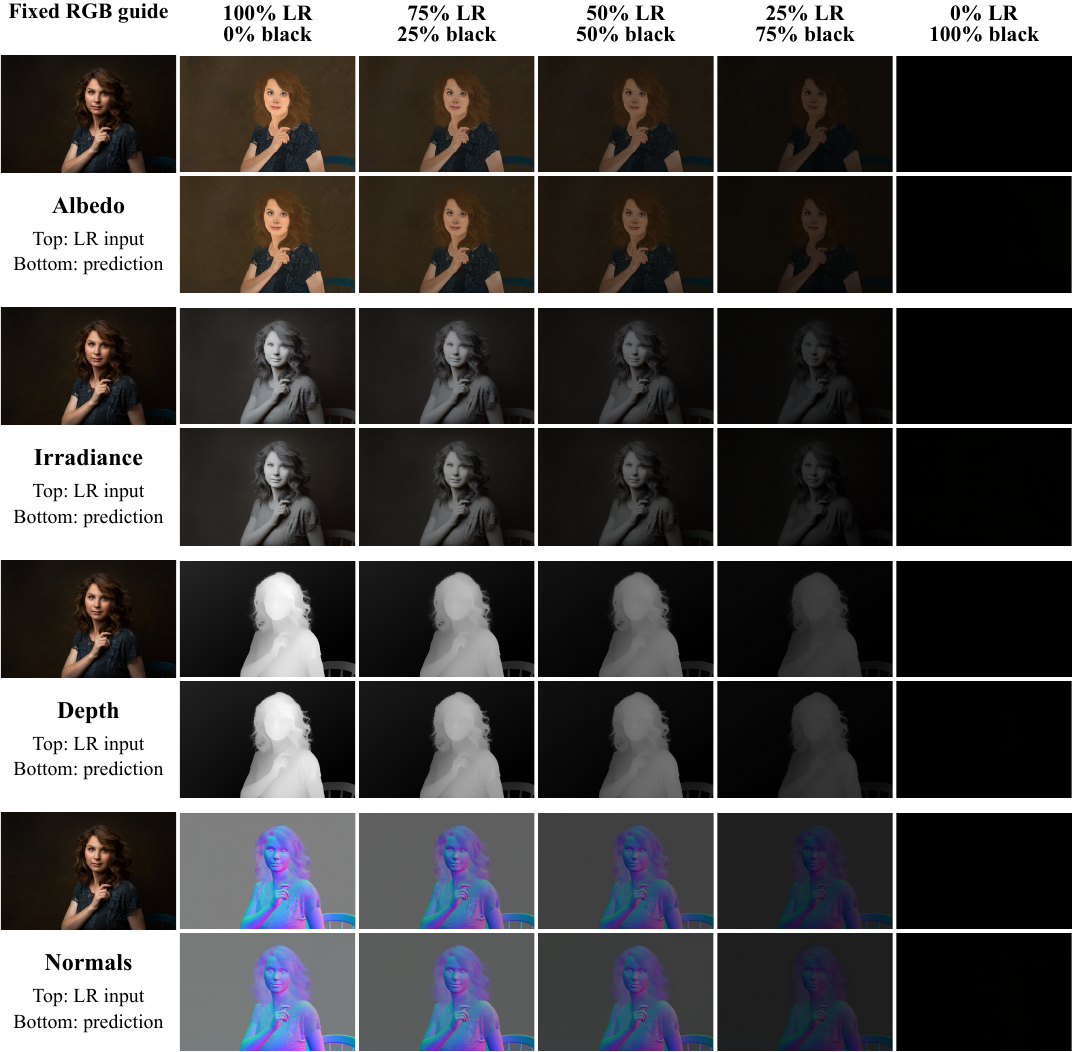}
\captionof{figure}{\textbf{Sensitivity to LR signal attenuation: portrait example.}
We use our model with the same five levels and display conventions as
\cref{fig:lr-attenuation-indoor}. Each input/prediction pair uses the
unchanged RGB guide shown at left. Predictions were computed at the
original $5572\times3713$ resolution; neither inference nor display
uses a square crop. Both examples are qualitative, no-ground-truth
deployment photographs, separate from the quantitative test cohort.}
\label{fig:lr-attenuation-portrait}
\end{minipage}
}]

\end{document}